\pdfoutput=1
\documentclass[conference]{IEEEtran}
\IEEEoverridecommandlockouts
\usepackage{times}
\usepackage[numbers]{natbib}
\usepackage{amsmath,amssymb}
\usepackage{graphicx,booktabs,array}
\usepackage[table]{xcolor}
\usepackage[bookmarks=true,hidelinks]{hyperref}
\hypersetup{
  pdfauthor={Nick Karydakis, Konstantinos Chatzilygeroudis},
  pdftitle={Terrain-Aware Whole-Body MPC for Agile Quadrupedal Locomotion},
  pdfsubject={Preprint},
  pdfkeywords={terrain-aware control, whole-body MPC, quadrupedal locomotion}
}

\newcommand{\R}{\mathbb{R}}
\newcommand{\norm}[1]{\left\lVert #1\right\rVert}

\newcommand{\ssqp}{\textsc{SSQP}}
\newcommand{\codelink}{\url{https://lar.upatras.gr/ssqp/}}
\newcommand{\videolink}{\url{https://youtu.be/U8LSuHdxcJ8}}

\begin{document}
\title{Terrain-Aware Whole-Body MPC\\for Agile Quadrupedal Locomotion}

\author{Nick Karydakis and Konstantinos Chatzilygeroudis$^*$%
\thanks{The authors are with the Laboratory of Automation \& Robotics (LAR), Department of Electrical \& Computer Engineering, University of Patras, GR-26504 Patras, Greece.}%
\thanks{$^*$Corresponding author: \href{mailto:costashatz@upatras.gr}{\tt\small costashatz@upatras.gr}.}%
\thanks{Code: \codelink.}%
\thanks{Supplementary video: \videolink.}}

\maketitle

\begin{abstract}
We present a terrain-aware whole-body model predictive controller (MPC) for agile quadrupedal locomotion that jointly optimizes whole-body motion, contact forces, and continuous foothold placement under explicit physical bounds. To run full rigid-body dynamics in real time, we introduce a reduced inverse-dynamics formulation that eliminates unactuated base accelerations while preserving exact base--joint inertial coupling and imposing explicit nonlinear bounds on recovered actuator torques. From an online local elevation map, we extract soft foothold references, fitted contact planes, oriented friction cones, and edge-aware touchdown regions, coupling the optimizer to hardware via contact-aided estimation, delay prediction, measured contact feedback, and asynchronous inverse-dynamics tracking. On 448 frozen test problems under a 12\,ms solve budget, our sequential quadratic programming (SQP) solver reaches deployment-grade physical tolerances on 100\% of stance, trot, and takeoff problems and 81--89\% of flight and landing problems, matching acados in acceptance while reaching acceptable iterates 1.4--2.2$\times$ faster and outperforming ProxDDP. In simulation, we show that our sensed-map controller matches an exact map across stairs, rough ground, and ramps where blind planning fails as difficulty increases, completing 108/120 obstacle-course runs, 30/30 in-place jumps, 27/30 flat forward jumps, and 63/90 platform jumps up to 20\,cm. On a physical Unitree Go2, we achieve 100/100 successive in-place jumps across ten runs with every solve under 12\,ms, and 22/30 operator-driven crossings of a 15\,cm pallet on the online sensed map with fewer than 1\% of solves over budget. We further verify fully onboard execution at 48\,Hz in a sample trotting run and demonstrate push recovery, jumping, and uneven-terrain traversal on hardware with the same unified controller.
\end{abstract}
\IEEEpeerreviewmaketitle

\section{Introduction}
Agile locomotion over uneven terrain tightly couples foot placement with whole-body dynamics: where a quadruped steps dictates its posture, contact forces, and actuator loads. Near step edges or on rough ground, a poor contact choice leaves little room to recover. Reinforcement learning captures these interactions implicitly and achieves robust perceptive locomotion and agile parkour \citep{miki2022learning,hoeller2024parkour,ntagkas2026pgtt}, yet requires extensive simulation training and reward shaping. It also offers limited interpretability and cannot explicitly enforce physical constraints online, making behavior difficult to diagnose or bound outside the training distribution. Perceptive model predictive control (MPC) instead embeds terrain geometry, robot dynamics, and physical limits directly inside an online optimal control problem (OCP) \citep{wensing2024optimization,jenelten2022tamols,grandia2023perceptive,corberes2025perceptive,olkin2025footholds}.

Existing perceptive and whole-body MPC methods trade off which couplings they retain. \citet{grandia2023perceptive} model rigid-body dynamics for the base alone, entering the legs kinematically through joint velocities, and soften horizon inequalities with relaxed barriers. \citet{khazoom2024tailoring} retain full-body dynamics and explicit constraints, but omit a terrain-perception pipeline; their uneven-ground walking does not use a sensed map to select or constrain future contacts. In this work, we combine sensed terrain geometry, full rigid-body dynamics, and explicit nonlinear constraints within a single predictive controller.

The numerical tools for this synthesis are well established: inverse-dynamics formulations expose actuator requirements directly \citep{mastalli2023inverse}, while structured sequential quadratic programming (SQP) and proximal trajectory optimization exploit the temporal sparsity of constrained optimal control \citep{jordana2025sqp,jallet2025proxddp,karydakis2026sqp}. Closing the loop on hardware remains difficult, however, because computation delay and model mismatch can outweigh gains in solver accuracy \citep{khazoom2024tailoring}, and contact-timing errors alter the conditions under which a plan executes \citep{katayama2022switching}.

\begin{figure*}[t]
 \centering
 \includegraphics[width=0.79\textwidth]{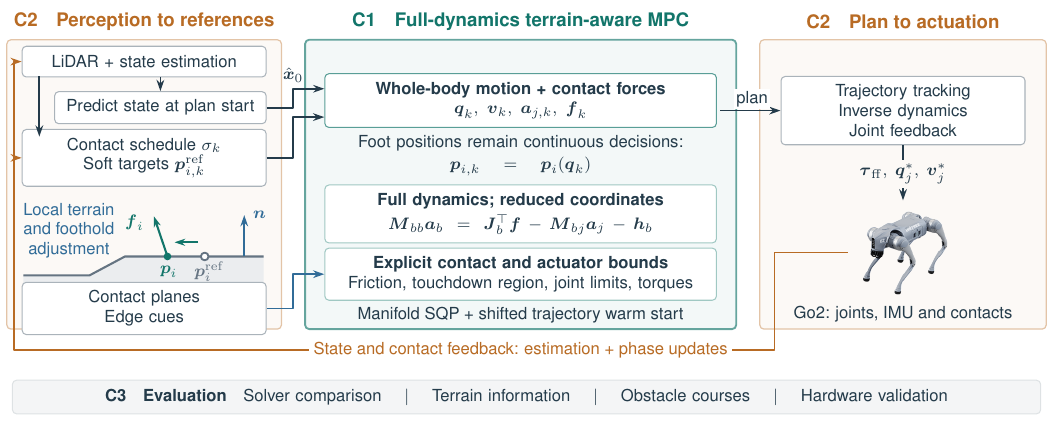}
 \vspace{-4pt}
 \caption{Overview of our terrain-aware whole-body MPC. \textbf{C1:} We extract soft foot references, fitted contact planes, oriented friction cones, and edge-aware touchdown regions from the elevation map, optimizing whole-body motion, contact forces, and continuous foot placement jointly. \textbf{C2:} Mapping, estimation, and delay prediction supply references and the initial state (left), while asynchronous inverse-dynamics tracking executes the plan (right) and measured contacts update estimation and phases. \textbf{C3:} We benchmark solvers on frozen problems, evaluate terrain perception, navigation, and jumps in simulation, and validate the controller on hardware. Contact schedules are external; terrain is schematic and the Go2 image is from Unitree Robotics.}
 \label{fig:overview}
\end{figure*}

We present a terrain-aware whole-body MPC that combines \textbf{whole-body dynamics}, \textbf{explicit physical constraints}, and \textbf{sensed terrain} while adjusting footholds continuously online (Fig.~\ref{fig:overview}). Specifically, we contribute:
\begin{enumerate}
 \item \textbf{Terrain-aware whole-body MPC.} We formulate a \emph{reduced inverse-dynamics} OCP that eliminates unactuated base accelerations to shrink the control space while preserving exact base--joint inertial coupling. Within each solve, we jointly optimize continuous footholds, joint accelerations, and contact forces under explicit actuator limits, fitted contact-plane friction cones, and edge-aware touchdown regions (Sections~\ref{sec:formulation}--\ref{sec:terrain}).
 \item \textbf{Real-time perception-to-actuation architecture.} We couple our custom structure-exploiting SQP solver (\ssqp{}) to hardware via online LiDAR elevation mapping, contact-aided state estimation, delay prediction, contact-driven phase updates, and asynchronous inverse-dynamics tracking, keeping nominal plans aligned with measured support (Sections~\ref{sec:solver}--\ref{sec:execution}).
 \item \textbf{Solver, simulation, and real-world validation.} We benchmark \ssqp{} against ProxDDP and acados on identical frozen OCPs, isolate the value of sensed terrain across simulation ablations, obstacle courses, and jumps, and validate the controller on a physical Unitree Go2 in repeated jumps, online-mapped terrain crossings, and 48\,Hz onboard trotting (Section~\ref{sec:experiments}).
\end{enumerate}

\section{Related Work}
\subsection{Perceptive MPC: dynamics and constraint treatment}
Single-rigid-body convex MPC enables fast dynamic trotting \citep{dicarlo2018dynamic} and offline trajectory optimization achieves high-power quadruped jumps \citep{nguyen2019optimized}, whereas online whole-body nonlinear MPC captures leg inertia and nonlinear kinematics directly \citep{neunert2018wholebody,meduri2023biconmp}. To handle rough terrain, \citet{jenelten2022tamols} optimize footholds and base motion jointly over multi-layer elevation maps. \citet{grandia2023perceptive} integrate mapping and MPC using base rigid-body dynamics with $\boldsymbol{M}_{bj}\boldsymbol{a}_j$ neglected, so legs enter only through joint velocities; they enforce horizon inequalities with relaxed barriers and defer physical limits to downstream whole-body control. On the contrary, we retain full inertial coupling and enforce explicit bounds inside the horizon. \citet{corberes2025perceptive} combine surface selection with full-body motion generation while penalizing friction in the cost, whereas we impose explicit friction and recovered-torque bounds alongside adjustable footholds inside the OCP.

\subsection{Full-body constrained control and terrain information}
\citet{khazoom2024tailoring} study full-body constrained nonlinear MPC, solver accuracy, delay, and self-collision avoidance, using prescribed foot heights for rough-ground walking. We instead incorporate sensed terrain directly into foothold references and contact constraints. \citet{olkin2025footholds} combine full-order constrained MPC with sampled contact polytopes for Go2 gap and height traversal on known terrain regions. We construct terrain online from a LiDAR elevation map, fit a contact plane per foothold, and bound touchdowns to a region on that plane in reduced inverse-dynamics coordinates. Table~\ref{tab:related} compares these formulations; in Section~\ref{sec:experiments}, we isolate the effect of terrain information by varying it within a single controller.

\begin{table}[t]
 \centering
 \caption{Comparison of perceptive and whole-body MPC formulations}
 \label{tab:related}
 \footnotesize
 \setlength{\tabcolsep}{1.9pt}
 \begin{tabular}{@{}>{\raggedright\arraybackslash}p{0.14\columnwidth}>{\raggedright\arraybackslash}p{0.205\columnwidth}>{\raggedright\arraybackslash}p{0.16\columnwidth}>{\raggedright\arraybackslash}p{0.265\columnwidth}>{\raggedright\arraybackslash}p{0.16\columnwidth}@{}}
 \toprule
 \textbf{Method} & \textbf{Dynamics} & \textbf{Inequalities} & \textbf{Terrain input} & \textbf{Per update} \\
 \midrule
 Grandia et~al.~\citep{grandia2023perceptive} & Full-body kinematics \& centroidal & Relaxed barriers in cost & Map, convex foothold regions, signed distance field & 1 SQP step, HPIPM \\
 \arrayrulecolor{black!25}\specialrule{0.3pt}{1.5pt}{1.5pt}\arrayrulecolor{black}
 Corb\`eres et~al.~\citep{corberes2025perceptive} & Full rigid body & Relaxed barriers in cost & Selected convex surfaces, foot refs & 1~Crocoddyl iter. \\
 \arrayrulecolor{black!25}\specialrule{0.3pt}{1.5pt}{1.5pt}\arrayrulecolor{black}
 Khazoom et~al.~\citep{khazoom2024tailoring} & Full rigid body, inverse dynamics & Explicit & Prescribed foot heights & 1 SQP step, OSQP \\
 \arrayrulecolor{black!25}\specialrule{0.3pt}{1.5pt}{1.5pt}\arrayrulecolor{black}
 Olkin--Ames~\citep{olkin2025footholds} & Full rigid body, inverse dynamics & Explicit & Known terrain, contact polytopes & 1 SQP step, HPIPM \\
 \midrule
 \textbf{This work} & Full rigid body, reduced inverse dynamics & Explicit & Sensed map, fitted planes, touchdown regions & Up to 2 SQP steps, HPIPM \\
 \bottomrule
 \end{tabular}
\end{table}

\subsection{Numerical foundations and contact timing}
Structured SQP \citep{jordana2025sqp,karydakis2026sqp}, augmented-Lagrangian and proximal trajectory optimization \citep{howell2019altro,jallet2025proxddp}, and inverse-dynamics nullspace methods \citep{mastalli2023inverse} underpin optimization-based legged control \citep{wensing2024optimization}. Acados \citep{verschueren2022acados} solves this problem class via SQP around HPIPM \citep{frison2020hpipm}, the same quadratic programming (QP) backend we use. Whereas most prior real-time controllers run one solver iteration per update (Table~\ref{tab:related}), we run up to two SQP iterations with a filter line search and early time-budget stopping. Because our reduction changes optimization coordinates while preserving mechanics, we benchmark against ProxDDP and acados on identical stage functions under unified physical residuals. Unlike methods that optimize switching times or discover gait and contact sequences jointly with motion planning \citep{katayama2022switching,tsikelis2024gait,tsikelis2025ahmp}, we update an external schedule between solves using measured or predicted touchdowns, keeping discrete sequencing outside the OCP.

\section{Terrain-Conditioned Whole-Body Optimal Control}
\label{sec:formulation}
\subsection{Notation and floating-base dynamics}
We represent the robot configuration as $\boldsymbol{q}\in\mathcal Q=SE(3)\times\R^{n_j}$, comprising the floating base and $n_j$ joint positions, with generalized velocity and acceleration $\boldsymbol{v},\boldsymbol{a}\in\R^{6+n_j}$ and state $\boldsymbol{x}=(\boldsymbol{q},\boldsymbol{v})$. Operators $\oplus$ and $\ominus$ denote manifold integration and difference compatible with the $SE(3)$ base representation \citep{jackson2021planning,tsiatsianas2025floatingbase}. For joint torques $\boldsymbol{\tau}\in\R^{n_j}$ and stacked contact forces $\boldsymbol{f}$, the rigid-body dynamics are
\begin{equation}
 \boldsymbol{M}(\boldsymbol{q})\boldsymbol{a}
 +\boldsymbol{h}(\boldsymbol{q},\boldsymbol{v})
 =\boldsymbol{S}^{\top}\boldsymbol{\tau}
 +\boldsymbol{J}_c(\boldsymbol{q})^{\top}\boldsymbol{f},
 \label{eq:rigid}
\end{equation}
where $\boldsymbol{M}$ is the mass matrix, $\boldsymbol{h}$ collects bias terms, $\boldsymbol{S}$ selects actuated coordinates, and $\boldsymbol{J}_c$ stacks contact Jacobians. Separating base and joint coordinates, with each force expressed in its Jacobian frame, yields
\begin{gather}
 \boldsymbol{M}_{bb}\boldsymbol{a}_b
 +\boldsymbol{M}_{bj}\boldsymbol{a}_j+\boldsymbol{h}_b
 =\boldsymbol{J}_b^{\top}\boldsymbol{f},\label{eq:base}\\
 \boldsymbol{\tau}
 =\boldsymbol{M}_{jb}\boldsymbol{a}_b+\boldsymbol{M}_{jj}\boldsymbol{a}_j
 +\boldsymbol{h}_j-\boldsymbol{J}_j^{\top}\boldsymbol{f}.
 \label{eq:torque}
\end{gather}
The contact schedule selects active forces at each stage, and all physical contact forces vanish in flight.

\subsection{Reduced inverse-dynamics optimal control}
We adopt an \emph{inverse-dynamics optimal control} (ID-OC) formulation \citep{mastalli2023inverse,khazoom2024tailoring}, where accelerations serve as controls. Standard ID-OC treats generalized accelerations and contact forces $(\boldsymbol{a}_b,\boldsymbol{a}_j,\boldsymbol{f})$ as decision variables, enforces the unactuated base equation \eqref{eq:base} as a stagewise equality constraint, and recovers torques algebraically via the actuated inverse-dynamics map \eqref{eq:torque}, $\boldsymbol{\tau}=\mathrm{ID}_j(\boldsymbol{q},\boldsymbol{v},\boldsymbol{a},\boldsymbol{f})$.

We go one step further and eliminate $\boldsymbol{a}_b$. Because $\boldsymbol{M}_{bb}(\boldsymbol{q})\in\R^{6\times 6}$ is symmetric positive definite, we solve \eqref{eq:base} directly via a $6\times 6$ factorization of $\boldsymbol{M}_{bb}$:
\begin{equation}
 \boldsymbol{a}_b=\boldsymbol{M}_{bb}^{-1}
 \big(\boldsymbol{J}_b^{\top}\boldsymbol{f}
 -\boldsymbol{M}_{bj}\boldsymbol{a}_j-\boldsymbol{h}_b\big).
 \label{eq:rid}
\end{equation}
This reduces the control vector to $\boldsymbol{u}=(\boldsymbol{a}_j,\boldsymbol{f})$, while we still recover torques through \eqref{eq:torque}. Because $\boldsymbol{M}_{bj}$ stays in \eqref{eq:rid}, joint motion remains inertially coupled to the floating base, preserving full rigid-body dynamics. We compute analytical derivatives of both $\boldsymbol{a}_b$ and the recovered torques $\boldsymbol{\tau}$ with respect to $(\boldsymbol{q},\boldsymbol{v},\boldsymbol{a}_j,\boldsymbol{f})$ by differentiating \eqref{eq:base}--\eqref{eq:torque} and reusing the $6\times 6$ factorization of $\boldsymbol{M}_{bb}$. Compared to full ID-OC with controls $(\boldsymbol{a}_b,\boldsymbol{a}_j,\boldsymbol{f})$, this elimination removes six decision variables and six equality constraints per stage (shrinking controls from 30 to 24 for 12 joints and four 3D forces). Both representations share the same physical model when costs, bounds, and integration match, though their numerical behavior can differ under a tight iteration budget.

We discretize the state transition with semi-implicit Euler at step $\Delta t$:
\begin{equation}
 \boldsymbol{v}_{k+1}=\boldsymbol{v}_k+\Delta t\,\boldsymbol{a}_k,\qquad
 \boldsymbol{q}_{k+1}=\boldsymbol{q}_k\oplus\Delta t\,\boldsymbol{v}_{k+1},
 \label{eq:integration}
\end{equation}
preserving the floating-base manifold. We handle contact switches through the force schedule and finite-step dynamics without an instantaneous impact reset, an approximation that matters most at landing where velocities can change faster than $\Delta t$.

\subsection{Receding-horizon problem and objective}
Given a terrain estimate $\mathcal T$ and contact schedule $\sigma_{0:N-1}$, we solve the receding-horizon OCP
\begin{align}
 \min_{\boldsymbol{x}_{0:N},\boldsymbol{u}_{0:N-1}}\quad &
 \sum_{k=0}^{N-1}\ell_k(\boldsymbol{x}_k,\boldsymbol{u}_k;\boldsymbol{r}_k)
 +\ell_N(\boldsymbol{x}_N)\label{eq:ocp}\\
 \text{subject to}\quad &\boldsymbol{x}_0=\hat{\boldsymbol{x}}(t+t_{\mathrm{predict}}),\nonumber\\
 &\boldsymbol{x}_{k+1}=F_{\Delta t}(\boldsymbol{x}_k,\boldsymbol{u}_k;\sigma_k),\nonumber\\
 &\underline{\boldsymbol{c}}_k
 \leq\boldsymbol{c}_k(\boldsymbol{x}_k,\boldsymbol{u}_k;\mathcal T,\sigma_k)
 \leq\overline{\boldsymbol{c}}_k,\nonumber
\end{align}
with terminal constraints on $\boldsymbol{x}_N$ alone. We initialize from the predicted state $\hat{\boldsymbol{x}}(t+t_{\mathrm{predict}})$ to compensate for measurement-to-execution delay, and pack base, posture, and foot targets into $\boldsymbol{r}_k$. We hold the contact schedule fixed during each solve and update it between calls using contact logic.

Using manifold-difference residuals $\boldsymbol{e}_{b,k}$ for base pose and $\boldsymbol{e}_{j,k}$ for posture, with $\norm{\boldsymbol{e}}_{\boldsymbol{W}}^2=\boldsymbol{e}^{\top}\boldsymbol{W}\boldsymbol{e}$ and positive semidefinite weights, we define the main stage objective as
\begin{align}
 \ell_k={}&\norm{\boldsymbol{e}_{b,k}}_{\boldsymbol{W}_{b,k}}^2
 +\norm{\boldsymbol{e}_{j,k}}_{\boldsymbol{W}_{j,k}}^2
 +\sum_i\norm{\boldsymbol{p}_i(\boldsymbol{q}_k)
             -\boldsymbol{p}^{\mathrm{ref}}_{i,k}}_{\boldsymbol{W}_{i,k}}^2\nonumber\\
 &+\norm{\boldsymbol{v}_k}_{\boldsymbol{W}_{v,k}}^2
 +\norm{\boldsymbol{a}_{j,k}}_{\boldsymbol{W}_{a,k}}^2
 +\norm{\boldsymbol{f}_k}_{\boldsymbol{W}_{f,k}}^2.
 \label{eq:objective}
\end{align}
We adapt $\ell_k$ to each contact mode via phase-dependent activations and flight-posture terms (we release all weight values in our code). Keeping foot positions $\boldsymbol{p}_i(\boldsymbol{q}_k)$ as soft costs lets the optimizer reconcile terrain references with dynamics and actuator limits. During swing, we fade the horizontal foot weight to a fraction of its stance value and measure foot height relative to the next foothold's contact plane (Section~\ref{sec:terrain}), ensuring that any shifted touchdown stays on its supporting plane.

\subsection{Actuator and contact constraints}
We enforce explicit bounds on joint positions, joint velocities, and recovered torques:
\begin{align}
 \underline{\boldsymbol{q}}_j&\leq\boldsymbol{q}_{j,k}\leq\overline{\boldsymbol{q}}_j,\qquad
 \underline{\boldsymbol{v}}_j\leq\boldsymbol{v}_{j,k}\leq\overline{\boldsymbol{v}}_j,\\
 \underline{\boldsymbol{\tau}}&\leq\boldsymbol{\tau}(\boldsymbol{x}_k,\boldsymbol{u}_k)\leq\overline{\boldsymbol{\tau}}.
\end{align}
For stance feet, we impose friction constraints on fitted contact planes (Section~\ref{sec:terrain}) and bound foot velocities componentwise from stage $k=1$ onward (since the measured initial velocity cannot change). We penalize foot height softly relative to the contact plane rather than imposing a hard equality constraint, preventing infeasibility when a scheduled stance foot lands late. Swing feet exert zero force.

\section{Terrain Representation and Reference Construction}
\label{sec:terrain}
\subsection{Local elevation mapping}
We transform incoming LiDAR points into the estimator world frame using acquisition-time poses and reject robot-body and near-foot returns using the joint configuration. Following robot-centric elevation mapping \citep{fankhauser2018probabilistic}, we fuse cell heights and uncertainties into a moving $200\times200$ grid at 2\,cm resolution ($4\times4$\,m) via gated scalar Kalman updates. To curb registration drift and suppress isolated outliers while preserving step edges, we align each sweep vertically against established cells and stance-foot geometry and apply spatial filtering. Between solves, we transfer complete map snapshots so terrain geometry stays fixed during linearization and line search, discarding sweeps during a jump and for 0.5\,s afterward while the base estimate is degraded.

\subsection{Contact planes fitted to the map}
We interpolate the map with a bicubic spline for reference queries, but avoid querying it inside the OCP because spline normals turn sharply at edges and amplify noise. Instead, we fit a least-squares contact plane to map cells within 4\,cm of each foothold, excluding points within 2\,cm of an edge, and cap plane tilt at 0.3\,rad (below the friction angle) so gravity support remains inside the friction cone. In world horizontal coordinates $(\xi,\eta)$, $h(\xi,\eta)=s_\xi\xi+s_\eta\eta+c$ defines the frame
\begin{equation}
 \boldsymbol{n}=\frac{(-s_\xi,-s_\eta,1)^{\top}}
 {\sqrt{1+s_\xi^2+s_\eta^2}},\;
 \boldsymbol{t}_1=\frac{(1,0,s_\xi)^{\top}}{\sqrt{1+s_\xi^2}},\;
 \boldsymbol{t}_2=\boldsymbol{n}\times\boldsymbol{t}_1.
 \label{eq:terrain-frame}
\end{equation}
With $f_n=\boldsymbol{n}^{\top}\boldsymbol{f}^{w}$ and $f_{t_i}=\boldsymbol{t}_i^{\top}\boldsymbol{f}^{w}$ for world force $\boldsymbol{f}^w$, we enforce the linearized friction pyramid
\begin{equation}
 0\leq f_n\leq\overline f_n,\qquad
 -\mu f_n\leq f_{t_1},f_{t_2}\leq\mu f_n.
 \label{eq:friction}
\end{equation}
Because each plane stays fixed within a solve, sliding a touchdown along it updates foot height without changing admissible force directions. For foot position $\boldsymbol{p}_i=(p_{i,\xi},p_{i,\eta},p_{i,z})$, we penalize the vertical distance to the plane
\begin{equation}
 d_i(\boldsymbol{q})=p_{i,z}(\boldsymbol{q})
 -h\big(p_{i,\xi}(\boldsymbol{q}),p_{i,\eta}(\boldsymbol{q})\big)
\end{equation}
to hold stance feet on their planes, gradually replacing the absolute height cost through swing.

\subsection{Edge-aware footholds and swing references}
Because smooth height fields mask discontinuities, we maintain edge-distance and step-height grids alongside the elevation surface. We leave occluded ground behind raised obstacles unknown and mark unknown cells bordering occluded ones as edges, avoiding extrapolation past observed terrain. We compute nominal footholds from the commanded velocity corrected by estimated base motion, then refine them with a local search that favors cells away from edges and avoids late-swing surface switches. Upon touchdown, we lock the estimated contact location as both the stance target and the odometry anchor.

We allow the optimizer to shift each future touchdown within a rectangular region on its contact plane, oriented with the base heading at touchdown. We set the region's half-sizes to 6\,cm along and 4\,cm across the heading, shrinking linearly to 2\,cm as edge distance drops. Placed once per touchdown and enforced on stages after an upcoming touchdown, this region pairs with the fading horizontal weight so the optimizer trades foot placement against whole-body motion while staying clear of edges. For swing references, we use a horizontal cosine blend clearing the highest sampled terrain, switching to a lift--translate--lower profile over rough ground.

\subsection{Coupling terrain geometry to whole-body updates}
With foot-position Jacobian $\boldsymbol{J}_{p_i}$, the plane-distance derivative
\begin{equation}
 \frac{\partial d_i}{\partial\boldsymbol{q}}
 =\begin{bmatrix}-s_\xi&-s_\eta&1\end{bmatrix}
 \boldsymbol{J}_{p_i}
 \label{eq:terrain-jacobian}
\end{equation}
couples horizontal foot adjustments on a slope to height changes and the joint motion needed to reach them in each SQP step. Map errors enter through the same geometry: height offsets perturb $d_i$, while horizontal misregistration shifts plane height and tilt near edges. In our no-map baseline, we replace the elevation map with a horizontal plane at the mean stance-foot landing height (held constant in flight) and rely on kinematics and contacts alone for leg odometry. Comparing sensed-map, exact-map, and no-map variants (Section~\ref{sec:experiments}) lets us separate map error from the benefit of terrain preview.

\section{Structured Optimization for Receding-Horizon Control}
\label{sec:solver}
\subsection{Tangent-space quadratic approximation}
We solve the OCP via SQP using our custom C++ library \ssqp{} (with Python bindings)\footnote{Code available at \codelink.}. For tangent increments $\boldsymbol{z}_k=(\delta\boldsymbol{x}_k,\delta\boldsymbol{u}_k)$ around $(\bar{\boldsymbol{x}},\bar{\boldsymbol{u}})$, the stagewise QP is
\begin{align}
 \min_{\delta\boldsymbol{x},\delta\boldsymbol{u}}\quad &
 \sum_{k=0}^{N-1}\left(\tfrac12\boldsymbol{z}_k^{\top}\boldsymbol{H}_k\boldsymbol{z}_k
 +\boldsymbol{g}_k^{\top}\boldsymbol{z}_k\right)\nonumber\\
 &+\tfrac12\delta\boldsymbol{x}_N^{\top}\boldsymbol{H}_N\delta\boldsymbol{x}_N
 +\boldsymbol{g}_N^{\top}\delta\boldsymbol{x}_N\label{eq:qp}\\
 \text{subject to}\quad &\delta\boldsymbol{x}_0=\boldsymbol{0},\nonumber\\
 &\delta\boldsymbol{x}_{k+1}
 =\boldsymbol{A}_k\delta\boldsymbol{x}_k+\boldsymbol{B}_k\delta\boldsymbol{u}_k
 +\boldsymbol{d}_k,\nonumber\\
 &\underline{\boldsymbol{c}}_k-\bar{\boldsymbol{c}}_k
 \leq\boldsymbol{C}_k\delta\boldsymbol{x}_k
 +\boldsymbol{D}_k\delta\boldsymbol{u}_k
 \leq\overline{\boldsymbol{c}}_k-\bar{\boldsymbol{c}}_k,\nonumber
\end{align}
where $\boldsymbol{d}_k$ is the tangent-space dynamics defect, $\boldsymbol{H}_k$ includes regularized cost curvature and available multiplier-weighted second-order terms, and neighboring-stage structure enables block-sparse factorization. We solve \eqref{eq:qp} with HPIPM \citep{frison2020hpipm} (at most 25 iterations, $10^{-4}$ tolerance) and relax state-only constraints at $k=0$ so measured initial states beyond a bound do not cause QP infeasibility.

\subsection{Globalization and warm starts}
We globalize steps with a filter line search that integrates tangent increments on the manifold, tracks objective, dynamics defects, and constraint violation, and increases regularization on failed steps. Before each linearization, we apply terrain and contact-mode updates. Between solves, we replace the initial state with predicted feedback and warm-start the trajectory by shifting the previous solution forward and extending its terminal state through the dynamics. We bound optimization time with both an iteration cap and a solve-time budget, terminating after an SQP iteration if another iteration of equal duration would exceed the budget. This budget covers optimization alone; total plan latency also includes reference construction and state prediction, and a slower second iteration can still overrun the cap.

\section{State Estimation, Contact Events and Execution}
\label{sec:execution}
We run mapping, optimization, and trajectory tracking asynchronously.

\subsection{Contact-aided state estimation}
Encoders supply joint positions and velocities, and the inertial measurement unit (IMU) provides orientation, angular rate, and linear acceleration. We estimate base position and world linear velocity with a translational Kalman filter that fuses inertial prediction with stance-foot odometry \citep{hartley2020contact}. For base-frame foot position $\boldsymbol{r}_i(\boldsymbol{q}_j)$, base-to-world rotation $\boldsymbol{R}_b$, and world contact anchor $\bar{\boldsymbol{p}}_i$, a stationary foot yields observations
\begin{equation}
 \boldsymbol{z}_{p,i}=\bar{\boldsymbol{p}}_i-\boldsymbol{R}_b\boldsymbol{r}_i,\quad
 \boldsymbol{z}_{v,i}=-\boldsymbol{R}_b
 \big(\boldsymbol{\omega}_b\times\boldsymbol{r}_i
       +\boldsymbol{J}_{r_i}\boldsymbol{v}_j\big),
\end{equation}
where $\boldsymbol{J}_{r_i}$ is the joint Jacobian of $\boldsymbol{r}_i$. We apply separate Mahalanobis gates to position and velocity innovations and propagate the filter inertially during flight. At touchdown, we project the estimated foot position onto the local terrain and lock it as the stance anchor until the next swing.

\subsection{Contact scheduling through a jump}
We sequence jumps through crouch, push, flight, landing, and recovery phases. Pre-takeoff base references drive the push; during flight, we disable contact forces and base tracking while using posture and joint-velocity costs to shape the legs. Because our 0.28\,s horizon is shorter than the 0.32\,s flight, we bridge successive solves across flight with phase references, followed by a landing force cap and recovery references. Between solves, we trigger landing upon measured early touchdown (excluding still-airborne feet from odometry), and we shift the schedule with a constant-gravity foot-height heuristic when touchdown is late. Detected touchdowns become stance targets and restore contact-aided estimation.

\subsection{Prediction and asynchronous trajectory tracking}
We predict each state sampled at $t_n$ forward to the plan start $t_s=t_n+t_{\mathrm{predict}}$ by adding the preceding plan's position and velocity change over $[t_n,t_s]$ and rotating the base orientation accordingly. We hold plans ready before $t_s$ until $t_s$ and stamp every published plan with its start time. Every 10\,ms, our command loop interpolates the latest plan at the elapsed time since its start, so the prior plan keeps playing until replaced. Late solves therefore increase plan age and begin at the current elapsed time rather than $k=0$, which lets us run the same controller on the robot's slower onboard computer even when some plans arrive past $t_s$ (Section~\ref{sec:timing}).

\subsection{Inverse-dynamics feedback and motor commands}
We recompute feedforward torques from planned forces and accelerations using the measured joint state, base orientation, and angular rates, while retaining the planned base linear velocity to avoid abrupt estimate jumps at touchdown. Combining joint acceleration feedback
\begin{equation}
 \boldsymbol{a}_j^{\mathrm{cmd}}=\boldsymbol{a}_j^*
 +\boldsymbol{K}_q(\boldsymbol{q}_j^*-\boldsymbol{q}_j)
 +\boldsymbol{K}_v(\boldsymbol{v}_j^*-\boldsymbol{v}_j)
\end{equation}
(gains in Table~\ref{tab:configuration}) with the scheduled forces, we map them through inverse dynamics (including armature) to clipped torque commands. On top of these torques, we add joint proportional--derivative (PD) feedback of 6\,Nm/rad and 4.9\,Nm\,s/rad for the hardware jumps (0.1\,Nm/rad and 0.63\,Nm\,s/rad in simulation, which holds feedback torque between commands). On hardware, we also query the plan ahead to compensate for motor delay, by 10\,ms for the jumps (Table~\ref{tab:configuration} lists both settings for the terrain crossings). Finally, we run a fallback monitor watching stale state or plans, non-finite commands, tracking error, and base tilt; any trigger terminates a trial and counts as a failure.

\section{Experiments}
\label{sec:experiments}

\begin{figure*}[t]
 \centering
 \includegraphics[width=0.87\textwidth]{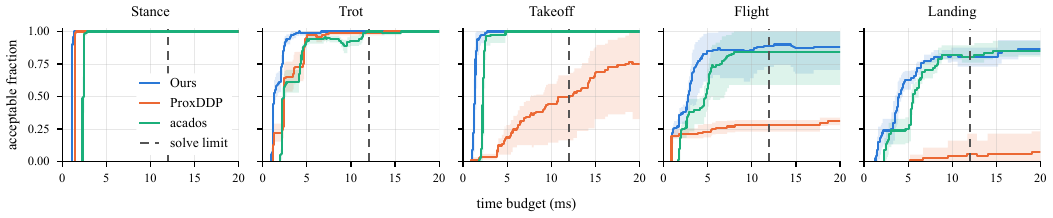}
 \vspace{-4pt}
 \caption{Frozen problems: fraction of test problems per phase whose iterate within a time budget meets deployment-grade physical tolerances for our solver, ProxDDP and acados (tuned settings). Bands show 95\% bootstrap intervals over source runs; dashed line marks the 12\,ms solve budget.}
 \label{fig:replay}
\end{figure*}

\subsection{Platform, measurements and comparisons}
We evaluate our controller on a Unitree Go2 with 12 actuated joints, an IMU, foot-contact sensors, and an L1 LiDAR. For our main hardware evaluations (H1 and H2), we run MPC on an external computer (Intel i9-14900K) over wired Ethernet through the Unitree SDK, and we use the same computer for our solver benchmark and simulations. We also deploy the controller fully onboard on the Go2's NVIDIA Jetson Orin NX and report solve times for a sample trotting run (Section~\ref{sec:timing}). In simulation, we execute in real time in \texttt{unitree\_mujoco} with a simulated L1, pinning the simulator and controller to separate CPU cores and rerunning any trial if background load exceeds one core. On hardware, we evaluate successive in-place jumps (H1) and operator-driven terrain crossings (H2). Table~\ref{tab:configuration} lists our controller settings, a subset of which we retune for H2; we keep schedules, references, and gains fixed within every comparison. In all hardware trials, we log IMU attitude, contacts, commands, clipping, and solve timing. We show a sample of our simulated and hardware results in the supplementary video\footnote{Supplementary video: \videolink.}.

\begin{table}[t]
 \centering
 \caption{Controller parameters}
 \label{tab:configuration}
 \footnotesize
 \setlength{\tabcolsep}{4pt}
 \begin{tabular}{@{}lll@{}}
 \toprule
 Parameter & Simulation, H1 & H2 \\
 \midrule
 Horizon (stages $\times$ duration) & $14\times20$\,ms & $26\times15$\,ms \\
 Trot cycle and duty factor & $0.48$\,s, $0.5$ & $0.54$\,s, $0.6$ \\
 Joint PD gains (Nm/rad, Nm\,s/rad) & $6$, $4.9$\textsuperscript{*} & $4$, $4$ \\
 Command lead for motor delay & $10$\,ms\textsuperscript{*} & $20$\,ms \\
 \midrule
 Acceleration feedback $\boldsymbol{K}_q$, $\boldsymbol{K}_v$ (s$^{-2}$, s$^{-1}$) & \multicolumn{2}{l@{}}{$25$, $10$ for every joint} \\
 State-prediction / command period & \multicolumn{2}{l@{}}{$15$\,ms\textsuperscript{\dag} / $10$\,ms} \\
 Solver budget; SQP / QP caps & \multicolumn{2}{l@{}}{$12$\,ms\textsuperscript{\dag}; $2$ / $25$ (HPIPM)} \\
 Friction $\mu$; force cap $\overline f_n$ & \multicolumn{2}{l@{}}{$0.4$; $200$\,N per foot} \\
 Stance velocity tolerance per axis & \multicolumn{2}{l@{}}{$0.2$\,m/s} \\
 Touchdown region half-sizes & \multicolumn{2}{l@{}}{$6$ / $4$\,cm (min $2$\,cm)} \\
 Hip / thigh / calf torque limits & \multicolumn{2}{l@{}}{$23.7$ / $23.7$ / $45.43$\,Nm} \\
 \bottomrule
 \end{tabular}
 \par\smallskip
 \parbox{\columnwidth}{\footnotesize \textsuperscript{*}H1 only; simulation uses $0.1$, $0.63$ and no lead. \textsuperscript{\dag}On the onboard computer, state prediction is $19$\,ms and the solver budget $17$\,ms.}
\end{table}

\subsection{Frozen optimal-control problems}
\label{sec:replay}
We compare our solver against ProxDDP~\citep{jallet2025proxddp} and acados~\citep{verschueren2022acados} on frozen problems recorded from simulated controller runs across stance, trot, takeoff, flight, and landing. Each snapshot freezes the initial state, schedule, references, weights, limits, contact planes, and warm start, which we verify by reproducing the deployed plan in a fresh process. Our adapters call our model's own stage functions, so all three solvers tackle the exact same reduced inverse-dynamics OCP. Our solver and acados also share the same HPIPM build, isolating the SQP layer. We use \ssqp{} 0.2, acados 0.6.0, and ProxDDP from Aligator 0.19.0.

We split the snapshots into 250 development problems (10 runs) and 448 test problems (13 runs), tuning each solver on the development set over its options (including defaults) to maximize the average acceptable fraction across budgets of 2, 4, 8, 12, and 20\,ms and all five phases. Every solver uses a shared $10^{-2}$ stopping tolerance on dynamics gap, constraint violation, and Lagrangian gradient, with identical HPIPM caps and tolerances for our solver and acados. We measure each test solve time as the median of five pinned-core runs (including model evaluation, derivatives, linearization, and QP solve, while excluding one-time ProxDDP/acados solver creation).

We score every iterate with an independent evaluator that normalizes dynamics defects and constraint violations using fixed physical scales $s_i>0$ (Table~\ref{tab:scales}):
\begin{equation}
 V_c=\max_{k,i}\frac{\max\{\underline c_{k,i}-c_{k,i},\,
 c_{k,i}-\overline c_{k,i},\,0\}}{s_i},
 \label{eq:violation}
\end{equation}
and analogously for tangent dynamics defects. We mark an iterate acceptable when both scaled maxima are $\leq 1$, and we compare objectives only where both solvers are acceptable within 20\,ms.

\begin{table}[t]
 \centering
 \caption{Evaluator physical scales}
 \label{tab:scales}
 \footnotesize
 \setlength{\tabcolsep}{3.5pt}
 \begin{tabular}{@{}ll@{\hspace{0.8em}}ll@{}}
 \toprule
 Dynamics defect & Scale & Constraint violation & Scale \\
 \midrule
 Base translation & $1$\,mm & Normal force, friction & $1$\,N \\
 Base rotation & $0.01$\,rad & Stance foot velocity & $0.01$\,m/s \\
 Joint positions & $0.01$\,rad & Touchdown region & $1$\,cm \\
 Velocities & $0.05$\,m/s, rad/s & Joint position & $0.01$\,rad \\
 & & Joint velocity & $0.1$\,rad/s \\
 & & Torque & $0.5$\,Nm \\
 \bottomrule
 \end{tabular}
\end{table}

Tuning improves every solver (Table~\ref{tab:replay}). Within 12\,ms, our solver and acados both succeed on 100\% of stance, trot, and takeoff problems and on 81--89\% of flight and landing problems, while ProxDDP trails in jump phases (Fig.~\ref{fig:replay}). Our solver reaches an acceptable iterate 1.4--2.2$\times$ faster than acados (1.2\,ms vs.\ 2.3\,ms for single-iteration solves). Where both a baseline and our solver meet tolerances within 20\,ms, objectives agree within 1\% in jump phases and are up to 10\% lower for the baselines in stance and trot.

\begin{table}[t]
 \centering
 \caption{Frozen-problem test results (tuned settings)}
 \label{tab:replay}
 \footnotesize
 \setlength{\tabcolsep}{4pt}
 \begin{tabular}{@{}l@{\hspace{0.8em}}ccc@{\hspace{0.8em}}ccc@{}}
 \toprule
 & \multicolumn{3}{c}{Acceptable at 12\,ms (\%)} & \multicolumn{3}{c}{Median first acceptable (ms)} \\
 \cmidrule(lr){2-4}\cmidrule(l){5-7}
 Phase & Ours & ProxDDP & acados & Ours & ProxDDP & acados \\
 \midrule
 Stance & 100 & 100 & 100 & \textbf{1.1} & 1.4 & 2.4 \\
 Trot & \textbf{100} & 99 & \textbf{100} & \textbf{1.3} & 2.4 & 2.3 \\
 Takeoff & \textbf{100} & 49 & \textbf{100} & \textbf{1.2} & 10.7 & 2.2 \\
 Flight & \textbf{89} & 28 & 84 & \textbf{2.8} & -- & 4.7 \\
 Landing & \textbf{81} & 6 & \textbf{81} & \textbf{3.9} & -- & 5.4 \\
 \midrule
 Test score (\%) & \textbf{86.2} & 48.6 & 69.8 & & & \\
 \bottomrule
 \end{tabular}
 \par\smallskip
 \parbox{\columnwidth}{\footnotesize Dash: $>50\%$ never acceptable within iteration limit (10, or 30 for ProxDDP). Default settings score 83.7, 42.3 and 67.7\%.}
\end{table}

\begin{figure*}[t]
 \centering
 \includegraphics[width=0.78\textwidth]{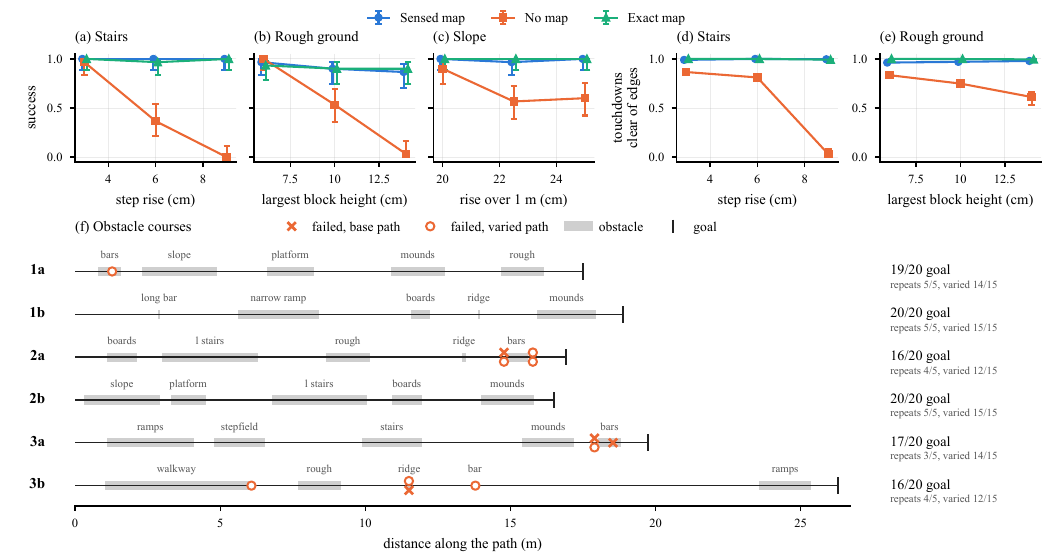}
 \vspace{-4pt}
 \caption{Simulation: (a--c) success versus difficulty on each terrain family for sensed, no-map and exact-map variants (95\% Wilson intervals); (d, e) share of touchdowns clear of edges on stairs and rough ground; (f) obstacle courses, showing failure locations along each path and goal counts. Touchdown geometry uses simulator ground truth.}
 \label{fig:terrain-results}
\end{figure*}

\subsection{Simulation: terrain information}
We compare our sensed-map controller with exact-map and no-map variants (Section~\ref{sec:terrain}) while trotting straight at 0.3\,m/s across three terrain families: four steps up and down (3, 6, and 9\,cm rises), rough ground of 25\,cm blocks (heights up to 6, 10, and 14\,cm), and a 1\,m ramp (20, 22.5, and 25\,cm rise). For each family, level, and variant, we run 30 matched seeds (810 trials total) fixing start pose within one stride, up to 5\,cm lateral offset, $3^\circ$ yaw, and block layout, and we test equivalence via two one-sided tests (TOST) and pairwise differences via McNemar's exact test. We count a trial as successful if the robot crosses the finish line and stands for 2\,s without a fall (IMU $<15$\,cm above true terrain or tilt $>45^\circ$), fallback, or timeout. Using simulator ground truth, we classify a touchdown as clear of edges when its true contact lies at least one foot radius from any terrain cell differing by $>2$\,cm in height (Fig.~\ref{fig:terrain-results}).

Our sensed-map controller matches the exact-map baseline (261 vs.\ 261/270 successes; 90\% confidence interval (CI) $\pm$2.7 percentage points (pp); TOST $p=0.003$ at a $\pm$5\,pp margin; 26--30/30 per cell). Without a map, success drops to 0, 1, and 18 of 30 at the hardest stairs, rough ground, and ramp, significantly worse than our sensed map in six of nine cells ($p\leq0.003$). Without a map, feet also land over edges far more often: 87, 81, and 3\% of touchdowns are clear of edges on the 3, 6, and 9\,cm stairs (at 9\,cm, mostly at the first step, where those trials end), and 83, 75, and 61\% on rough ground, versus $\geq 96\%$ with the sensed map and $\geq 99\%$ with the exact map (Fig.~\ref{fig:terrain-results}d, e). Sensed-map errors cause slightly more edge contacts on rough ground with no measurable loss in success; nearly all failures are fallbacks, and all three falls occur without a map.

\begin{figure*}[t]
 \centering
 \includegraphics[width=0.80\textwidth]{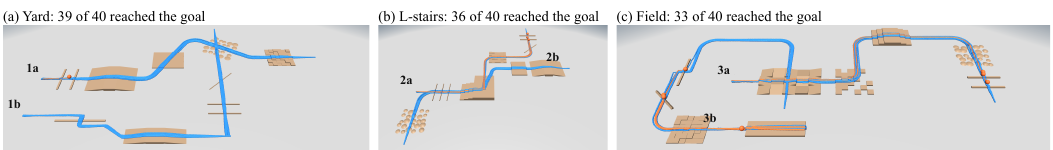}
 \vspace{-4pt}
 \caption{Obstacle-course maps with path names at their starts. Curves show true base tracks of all 40 trials per map: blue for goal reached, orange for failed (dot at failure point).}
 \label{fig:map-views}
\end{figure*}

\subsection{Simulation: obstacle courses}
We evaluate navigation on three obstacle-course maps of increasing difficulty, each containing two 16.5--26.3\,m paths across five obstacles (bars, ramps, stairs, rough blocks, mounds, and a stepfield) using forward, arc, lateral, diagonal, backward, and in-place turning motions. We use a true-pose path follower as a stand-in operator that corrects drift online (0.3\,m/s forward, 0.15\,m/s lateral/backward, 0.2\,m/s diagonal, 0.5\,rad/s turning). On each path, we run 5 nominal repeats and 15 randomized variations (120 trials total; up to 15\,cm lateral path shift, 10\,cm segment-end shift, $\pm 20\%$ speed scaling, and start-pose spread). We count a trial as successful if the robot reaches within 0.25\,m of the goal and stands for 2\,s without a fall, fallback, $>0.5$\,m deviation, 10\,s stall, or timeout (Fig.~\ref{fig:map-views}).

The robot reaches the goal in 108/120 trials (95\% Wilson: 0.83--0.94): 26/30 repeats and 82/90 variations (Fig.~\ref{fig:terrain-results}f). All 12 failures are tracking fallbacks (eight at bars, ten walking forward). Median path tracking is 0.7\,cm root mean square, successful runs stay within 1.5\% of commanded duration, and $\geq 99.4\%$ of touchdowns are clear of edges.

\begin{figure*}[t]
 \centering
 \includegraphics[width=0.74\textwidth]{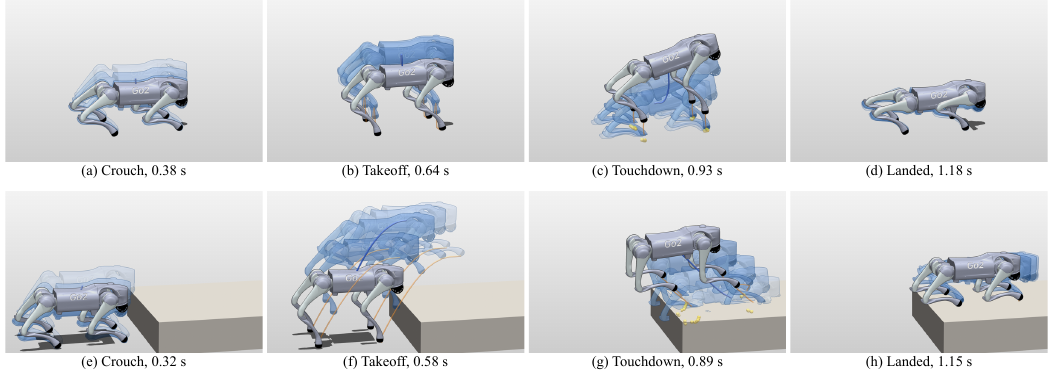}
 \vspace{-4pt}
 \caption{Simulated jumps in place (a--d) and onto a 20\,cm platform (e--h) at the same scale. Each panel overlays the robot and its 0.28\,s MPC plan at true pose: shaded robot copies forward in time, planned foot paths (orange), center-of-mass path (blue) and planned touchdowns (yellow, shown through the terrain). Before touchdown (c, g), planned feet pass below terrain until measured touchdown triggers landing.}
 \label{fig:jump}
\end{figure*}

\subsection{Simulation: jumps}
We evaluate five jumping tasks over 30 seeds each (150 trials total): in-place jumps, 0.6\,m flat forward jumps, and forward jumps onto 10, 15, and 20\,cm platforms. For platform jumps, our controller detects the step directly from its sensed map and targets rear-foot placement 20\,cm past the edge. Across seeds, we vary the initial pose by up to 5\,cm laterally, $3^\circ$ in yaw, and 12--18\,cm from the front feet to the platform edge. We count a trial as successful when the robot survives for 3.5\,s after the jump trigger without a fall (IMU $<5$\,cm or tilt $>45^\circ$) or fallback, finishing with all four feet on the platform.

\begin{table}[t]
 \centering
 \caption{Simulated jump results}
 \label{tab:jumps}
 \footnotesize
 \setlength{\tabcolsep}{4pt}
 \begin{tabular}{@{}lcc@{\hspace{0.8em}}cccc@{}}
 \toprule
 & & & \multicolumn{4}{c}{Failures} \\
 \cmidrule(l){4-7}
 Task & Success & 95\% CI & Air & Short & Landing & Recovery \\
 \midrule
 In place & 30/30 & 0.89--1.00 & 0 & -- & 0 & 0 \\
 Forward, flat & 27/30 & 0.74--0.97 & 0 & -- & 3 & 0 \\
 Platform 10\,cm & 19/30 & 0.46--0.78 & 1 & 1 & 6 & 3 \\
 Platform 15\,cm & 22/30 & 0.56--0.86 & 2 & 1 & 4 & 1 \\
 Platform 20\,cm & 22/30 & 0.56--0.86 & 4 & 1 & 3 & 0 \\
 \bottomrule
 \end{tabular}
 \par\smallskip
 \parbox{\columnwidth}{\footnotesize Air: pre-touchdown; Short: rear foot short of edge; Landing: within 0.5\,s of touchdown; Recovery: later recovery steps.}
\end{table}

\begin{figure*}[t]
 \centering
 \includegraphics[width=0.78\textwidth]{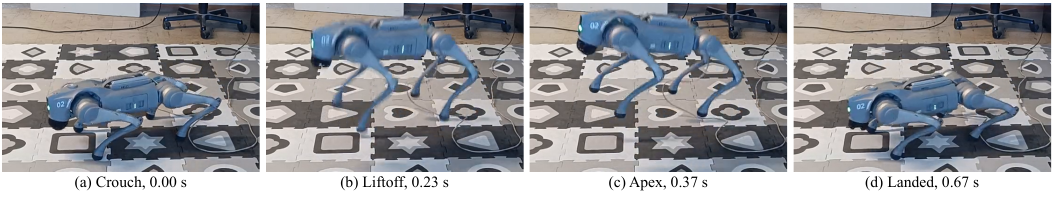}
 \vspace{-4pt}
 \caption{Hardware jump in place on the Unitree Go2 under the unified MPC: (a) crouch, (b) liftoff, (c) flight apex with all four feet airborne, and (d) landed compression before recovery.}
 \label{fig:hardware-jump-frames}
\end{figure*}

\begin{figure}[t]
 \centering
 \includegraphics[width=0.76\columnwidth]{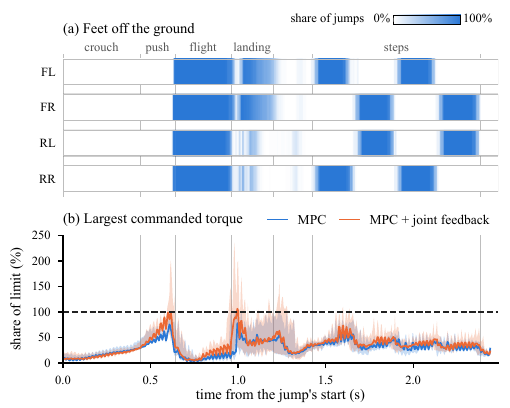}
 \vspace{-4pt}
 \caption{Hardware successive in-place jumps (100 jumps, 10 runs). (a) Share of jumps with each foot airborne vs.\ planned phases. (b) Largest torque over all motors as share of its limit, for the MPC torque alone and with joint feedback added (median and range).}
 \label{fig:hardware-jumps}
\end{figure}

Across these tasks, the robot succeeds in 30/30 in-place jumps, 27/30 flat forward jumps, and 19/30, 22/30, and 22/30 jumps onto the 10, 15, and 20\,cm platforms (Table~\ref{tab:jumps}). The 10\,cm platform trails slightly (Fisher $p=0.58$), because its larger drop from apex (9\,cm versus 5--7\,cm on the higher platforms) leads to more landing failures. Successful forward jumps reach median takeoff velocities of 1.0--1.3\,m/s forward and 1.8--2.1\,m/s upward, stay airborne for 0.33--0.41\,s, and place the rear feet 8--15\,cm past the platform edge. Among the 30 failed forward jumps, 16 fail within 0.5\,s of landing, 4 during recovery, 7 while airborne, and 3 by landing short of the edge; only 3 trials end in falls (all on the 15\,cm platform), while the remaining failures are fallbacks. Because planned stance leaves foot height unconstrained until measured touchdown triggers landing, airborne trajectories dip 8--17\,cm below the terrain in 18 recorded successful jumps (Fig.~\ref{fig:jump}). Takeoffs begin from a 19\,cm crouch with no non-foot contact, whereas after touchdown the calves or thighs contact the surface in 73/116 landed forward jumps. Across all five tasks, per-task median solve times stay within 2.1--2.4\,ms, with only 6 solves overall exceeding the 12\,ms budget.

\begin{figure*}[t]
 \centering
 \includegraphics[width=0.92\textwidth]{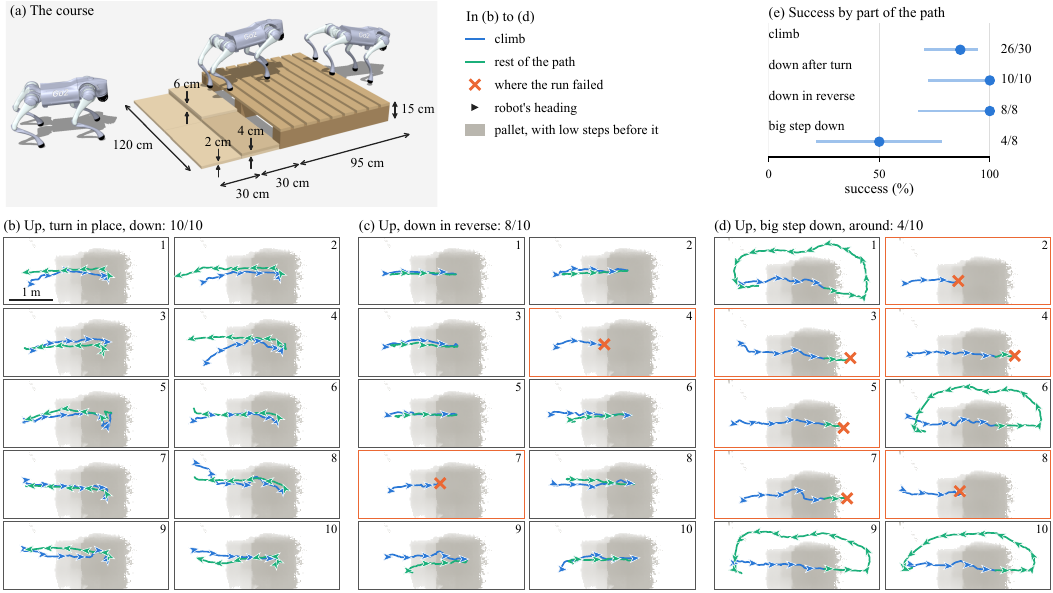}
 \vspace{-4pt}
 \caption{Hardware terrain crossings (30 runs). (a) The course to scale, with heights measured from the floor. (b--d) The base track of every run from above, over the median of the runs' maps. (e) Success by part of the path, out of the runs that reached it (95\% Wilson intervals).}
 \label{fig:hardware-terrain}
\end{figure*}

\begin{figure*}[t]
 \centering
 \includegraphics[width=0.92\textwidth]{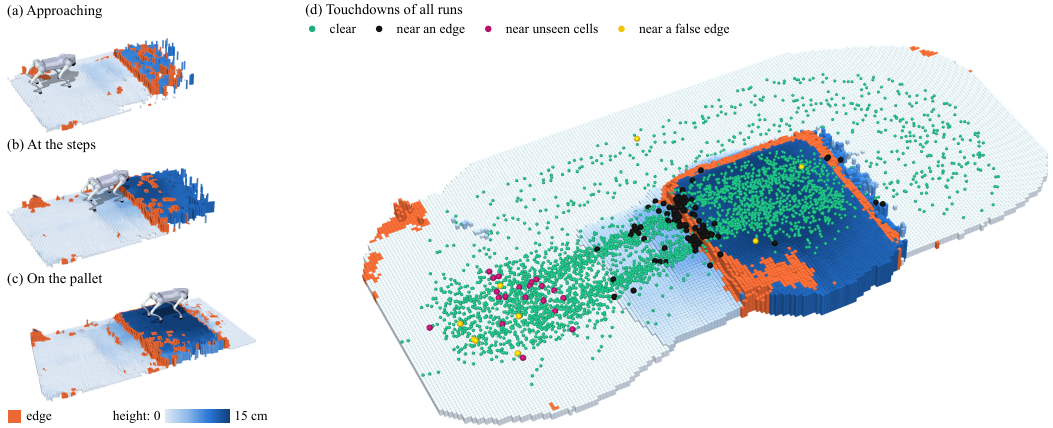}
 \vspace{-4pt}
 \caption{Sensed terrain on the robot. (a--c) The LiDAR map in use at three moments of one climb. (d) Touchdowns of all 30 runs over the median of their maps, each classified on its own run's map at that time. Edges are cells next to a height step of more than 2\,cm; false edges appear only in that run's map. The orange patch on the pallet's near corner comes from LiDAR returns inside its slots.}
 \label{fig:hardware-touchdowns}
\end{figure*}

\subsection{Hardware: successive jumps and generic motions}
On hardware, we count every trial start toward outcomes, including falls, fallbacks, and interventions. In H1, we run ten trials in which a script triggers ten successive in-place jumps whenever the robot has stood still for 2\,s, with no gamepad input. We detect liftoff and touchdown directly from the foot-contact sensors and compute takeoff speed $gt/2$ from flight duration $t$ without relying on state estimation.

All 10 runs and all 100 jumps succeed (95\% Wilson: 0.96--1.00). Median flight is 0.328\,s (planned 0.32\,s), takeoff speed 1.61\,m/s (planned 1.57\,m/s), liftoff 6\,ms early, touchdown 2\,ms late, and full recovery within 2.43--2.49\,s. The robot lands a median $15^\circ$ nose-up with 0.1--0.2\,s front-foot bounce (Figs.~\ref{fig:hardware-jump-frames} and~\ref{fig:hardware-jumps}a). Knees reach torque limits at push-off; clipped commands comprise a median 0.25\% of jump command samples, occurring at push-off and touchdown where joint damping adds to saturated feedforward torque (Fig.~\ref{fig:hardware-jumps}b). Hottest motor temperature rises from 26 to $35^\circ$C across the 10 runs.

Beyond repeated jumps, we deploy the same unified controller, retuned for H2 (Table~\ref{tab:configuration}), for general real-world locomotion, including uneven-terrain and platform trotting as well as push recovery, as shown in the supplementary video. We evaluate the terrain crossings quantitatively next.

\begin{figure}[t]
 \centering
 \includegraphics[width=0.78\columnwidth]{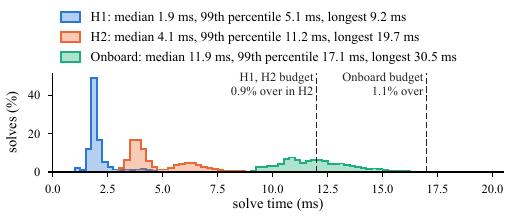}
 \vspace{-4pt}
 \caption{Hardware solve-time distributions against each solve budget: 12\,ms on the external computer and 17\,ms onboard. The jumps (H1, 23\,918 solves) and the terrain crossings (H2, 39\,241 solves) run on the external computer, and the sample trotting run (Onboard, 4\,805 solves) on the robot's Jetson. Six onboard solves are past the end of the axis.}
 \label{fig:solve-times}
\end{figure}

\subsection{Hardware: terrain crossings}
\label{sec:hardware-terrain}
In H2, we drive the Go2 by gamepad over a 15\,cm pallet preceded by two low steps, relying solely on the map built online from its LiDAR (Fig.~\ref{fig:hardware-terrain}a). Every run starts on the floor and climbs the steps (whose largest rise is 9--11\,cm, comparable to our hardest simulated stairs) before taking one of three return paths: turning in place and walking back down the steps, reversing down them, or stepping down the pallet's full height and walking around the course to the start. We run each path ten times with identical settings and count a run as successful only if the robot completes its path without a fall, fallback, or intervention.

The robot completes 22/30 runs (95\% Wilson: 0.56--0.86): 10/10 when turning, 8/10 in reverse, and 4/10 with the full step down (Fig.~\ref{fig:hardware-terrain}b--d). It makes 26 of 30 climbs and all 18 descents over the steps, but only 4 of the 8 steps down the full 15\,cm (Fig.~\ref{fig:hardware-terrain}e). All eight failures are fallbacks, six from joint tracking error and two from base tilt.

Because we do not use external tracking, we check every touchdown against the map the controller held at that instant. Across 4\,178 touchdowns, 96.1\% land clear of edges and unseen cells, 3.4\% land near an edge (mostly at the pallet's front), and 0.5\% land near unseen cells (Fig.~\ref{fig:hardware-touchdowns}), with feet touching down a median 0.7\,cm above the mapped height.

\subsection{Timing, actuation and statistical reporting}
\label{sec:timing}
On hardware, our 23\,918 jump-run solves achieve a median of 1.9\,ms, 99th percentile of 5.1\,ms, and max of 9.2\,ms with zero overruns (Fig.~\ref{fig:solve-times}). In H2, fewer than 1\% of the 39\,241 solves exceed the 12\,ms budget (median 4.1\,ms, 99th percentile 11.2\,ms, max 19.7\,ms). Across the 779 successful simulated terrain and course runs ($\sim 10^6$ solves), we measure a median solve time of 2.84\,ms, 99th percentile of 4.77\,ms, and 53 overruns (0.005\%, max 33\,ms), with command clipping in 169 trials on $\leq 0.2\%$ of samples (median max excess 1.5\,Nm, worst 29\,Nm; command quantities). Throughout, we report 95\% Wilson intervals for success counts and medians over successful trials for continuous metrics.

\textbf{Onboard computation.} To measure timing onboard the robot, we record a 100\,s sample run of flat-ground trotting with all computation on the Jetson. We keep the H1 settings but raise the solver budget to 17\,ms and state prediction to 19\,ms, since a single SQP iteration often exceeds 12\,ms onboard. This run is a timing sample and does not measure reliability. Across 4\,805 solves, we measure a median solve time of 11.9\,ms, 99th percentile of 17.1\,ms, and max of 30.5\,ms (reached at startup), with 1.1\% of solves over budget (Fig.~\ref{fig:solve-times}). Because we check the budget only between SQP iterations, every solve completes one iteration, and only one solve has time for a second. The longer prediction leaves little slack to send commands before the next solve, reducing our replanning rate from 50\,Hz to 48\,Hz. Mapping a recorded LiDAR sweep on the Jetson takes about 19\,ms, well within the 71\,ms between sweeps.

\section{Discussion and Conclusion}
We presented a terrain-aware whole-body MPC that retains full base--joint inertial coupling and explicit physical bounds while adjusting footholds continuously on a sensed map. By embedding fitted contact planes and edge-aware touchdown regions in each SQP step, we let the optimizer trade foot placement directly against body motion and actuator torque, while our asynchronous tracker and contact feedback keep plans aligned with measured support.

We leave several effects outside the OCP: we prescribe contact order externally, omit instantaneous impact resets at touchdown, do not propagate map uncertainty stochastically, and omit body-collision constraints. Because we fit one plane per foothold, edges act solely through foothold search and the touchdown region. These limits matter most near support discontinuities and rapid contact transitions, where feedback torques and late touchdowns also perturb nominal feasibility. Running fully onboard also requires a shorter prediction horizon to stay within compute limits.

Across simulated terrain and obstacle courses, our sensed-map controller matched an exact map with zero falls (all failures were fallbacks, mainly at bars), whereas blind planning quickly degraded. Our jump trials expose the bottleneck of external scheduling: airborne plans dip below terrain until measured touchdown triggers landing, and most failures occur at or near landing, suggesting that adaptive landing scheduling could raise jump reliability more than further MPC tuning. On hardware, we completed 100/100 in-place jumps with every solve within 12\,ms and 22/30 terrain crossings with fewer than 1\% of solves over budget: 26 of 30 climbs onto a 15\,cm pallet and all 18 descents over low steps, but only 4 of 8 steps down the pallet's full height. We also ran the controller fully onboard at 48\,Hz in a sample trotting run (almost always completing one SQP iteration per solve) and demonstrated robust trotting, jumping, terrain and platform traversal, and push recovery in the supplementary video, confirming a unified real-time MPC that combines reduced inverse dynamics, sensed geometry, and explicit bounds.

\bibliographystyle{plainnat}
\bibliography{references}
\end{document}